\documentclass[conference,letterpaper]{IEEEtran}
\IEEEoverridecommandlockouts

\usepackage{cite}
\usepackage{amsmath,amssymb,amsfonts}
\usepackage{amsthm}
\usepackage{algorithm}
\usepackage{algorithmic}

\usepackage{graphicx}
\usepackage{booktabs}
\usepackage{placeins}
\usepackage{microtype}
\usepackage[hidelinks]{hyperref}

\hypersetup{
  pdftitle={ALPS: Admissible Locality and Payload Semantics for Region-Based Parallel Mining},
  pdfauthor={M Mohaiminul Islam and Taukir Ahmed}
}

\newtheorem{theorem}{Theorem}
\newtheorem{proposition}{Proposition}

\newtheorem{corollary}{Corollary}

\begin{document}

\title{$ALPS$: Admissible Locality and Payload Semantics\\
for Region-Based Parallel Mining}

\author{\IEEEauthorblockN{M Mohaiminul Islam}
\IEEEauthorblockA{\textit{Department of Computer Science and}\\
\textit{Telecommunication Engineering}\\
\textit{Noakhali Science and Technology University}\\
\texttt{niloy8649@gmail.com}}
\and
\IEEEauthorblockN{Taukir Ahmed}
\IEEEauthorblockA{\textit{Department of Computer Science and}\\
\textit{Telecommunication Engineering}\\
\textit{Noakhali Science and Technology University}\\
\texttt{taukircste@gmail.com}}}

\maketitle

\begin{abstract}
Region-based parallel mining assigns transactions to independently validating
regions. When regions read the same starting state and merge accepted updates,
payload-based placement can split debits of one balance and produce a negative
balance. This paper characterises balance-safe placement in that execution
model and evaluates whether a sender-local allocator can improve token
retrieval. It proves that guarded-key locality is necessary and sufficient for
balance non-negativity under same-snapshot, additive-merge execution without
cross-region coordination. ALPS enforces the stronger sender locality needed
for account-wide Ethereum nonces and combines semantic distance, interaction
cut, and historical-load control. The evaluation uses four Ethereum and BNB
Smart Chain traces of 145,372 recorded on-chain direct calls. Across 24 static
settings, ALPS lowered the interaction cut relative to balanced sender
$k$-means in all settings; retrieval locality improved in 19, tied in two,
and worsened in three. In a prospective 70/30 holdout,
ALPS scanned 4,404 rows at 90.78\% suffix recall, versus 8,312 rows at 88.46\%
for a causal METIS adaptation, while incurring a higher interaction cut (.592
versus .097) and load imbalance (1.534 versus 1.191). The results identify a
balance-safe option for retrieval-oriented workloads whose scan savings
justify the interaction, load, and allocation costs; they do not establish
end-to-end latency gains.
\end{abstract}

\begin{IEEEkeywords}
blockchain, parallel mining, transaction partitioning, clustering, state
conflicts, Ethereum
\end{IEEEkeywords}

\section{Introduction}

State-based blockchains often process transactions in sequence because validity
depends on shared state~\cite{wood2025}. Region-based parallel mining~\cite{chishti2021}
divides pending transactions among independent regions and joins their blocks
at a barrier. Because the regions validate against the same committed state,
placement determines whether their accepted updates can be merged safely.

Semantic sharding improves retrieval~\cite{zhen2024semantichain}, while
workload-aware placement reduces cross-shard traffic
~\cite{txallo2023,wang2024orbit,zhang2025mosaic} and conflict-oriented systems
change ordering or scheduling~\cite{hong2023prophet,liu2026concordia}. These
lines do not characterise admissible placement for independent barriers.

\begin{figure*}[t]
\centering
\includegraphics[width=.98\textwidth]{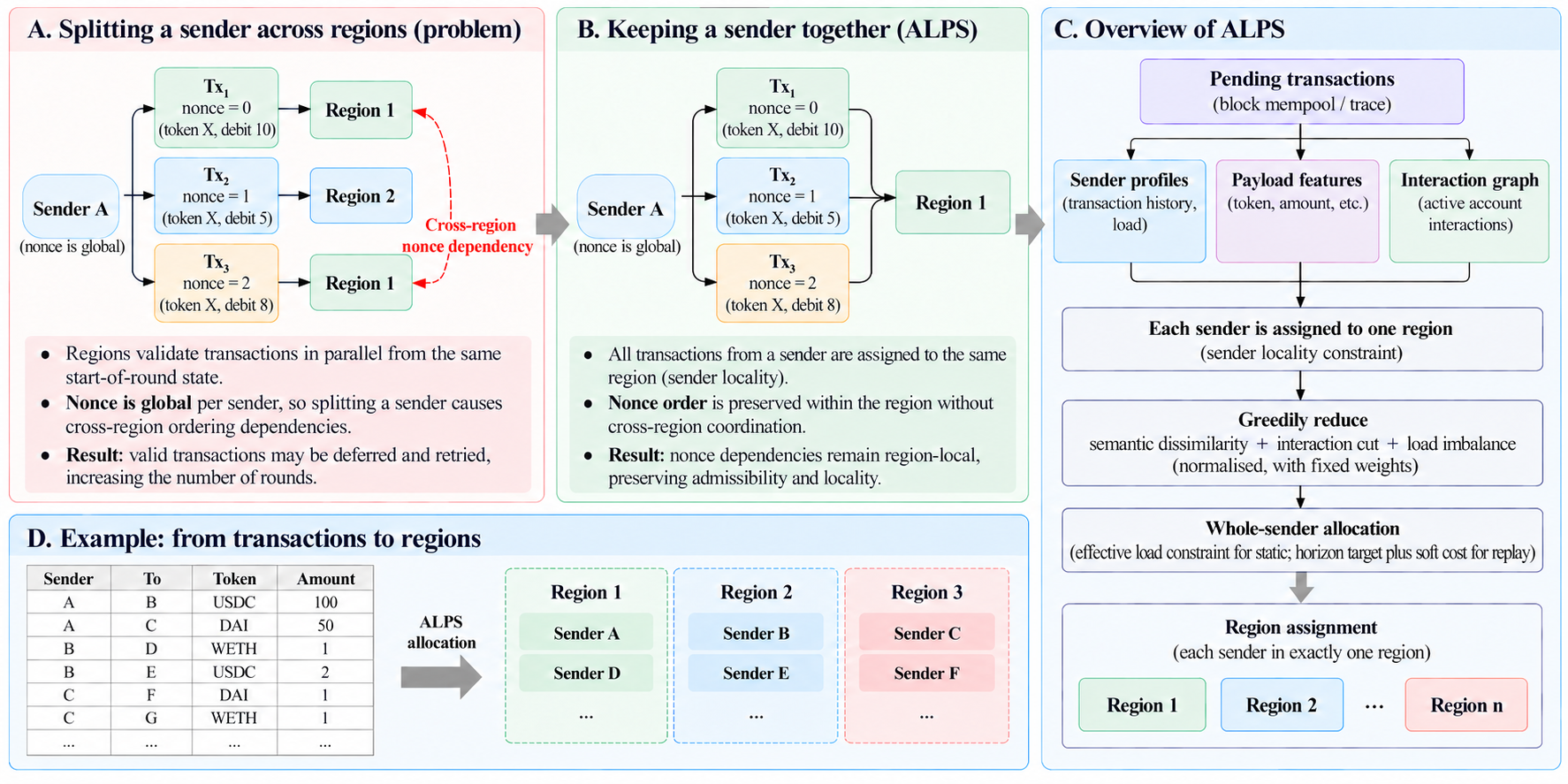}
\caption{ALPS overview. Splitting one sender creates cross-region account-nonce
dependencies (A); sender-local assignment keeps those dependencies within one
region (B). ALPS combines sender profiles, payload features and active-sender
interactions subject to whole-sender placement (C), producing a regional
allocation such as the illustrative direct ERC-20 mapping in (D).}
\label{fig:pipeline}
\end{figure*}

Grouping calls by payload can keep related token operations close and reduce
the number of regions scanned by an asset query. Payload, however, identifies
an operation rather than the balance it debits. This paper defines
\emph{guarded-key locality} as the same-region rule needed to protect that
balance. Ethereum's account-wide nonce also creates dependencies across a
sender's token calls. ALPS therefore assigns all calls from one sender to one
region, a stronger rule that keeps those dependencies local.
Figure~\ref{fig:pipeline} illustrates the nonce dependency and the resulting
whole-sender allocation.

The main contributions of this paper are:

\begin{itemize}
\item The admissibility theorem characterises balance-safe partitions for concurrent, same-snapshot
regional execution with additive merging and no cross-region serialization:
all debits of each guarded key must be region-local.

\item ALPS combines sender-indivisible placement with weighted
semantic prototypes, an interaction-graph cut, and historical-load control
with a static capacity target met without relaxation in all reported static allocations.
Exact whole-sender moves give monotone local
refinement; a chronological extension pins new senders.

\item The evaluation uses four direct-call traces (145,372 calls) for the
principal allocation, scheduling, and retrieval experiments, including
prospective replay, ablations, METIS, and a TxAllo-inspired allocation
heuristic. A separate 17,445-event transfer-log trace supports
additional balance-safety stress testing.
\end{itemize}

Our contribution is the formal characterisation of balance-safe admissibility
under same-snapshot additive merging, its distinction from account-wide nonce
locality, and its integration as a constraint in retrieval-aware transaction
allocation. The theorem applies to uncoordinated independent barriers;
sender grouping and the individual optimisation primitives are established.

\section{Related Work}

Regional parallel mining supplies the independent-barrier model
~\cite{chishti2021}. Other work manages dependencies through re-execution
~\cite{dickerson2017,gelashvili2023}, static analysis
~\cite{bartoletti2021theory}, scheduling
~\cite{amiri2019parblockchain,chen2021peep,liu2026concordia}, speculation
~\cite{xu2025vegeta}, object-level independence~\cite{blackshear2024sui},
or cross-shard ordering and coordination
~\cite{hong2023prophet,amiri2021sharper,monoxide2019}. The theorem here applies
only to uncoordinated same-snapshot additive merging.

SemantiChain studies semantic sharding and retrieval
~\cite{zhen2024semantichain}; ALPS evaluates token-query scan work for
sender-local direct calls, without implementing its storage architecture.
Workload-aware placement includes transaction graphs~\cite{optchain2019},
object migration~\cite{shardscheduler2021}, broker accounts
~\cite{brokerchain2022}, and adaptive account allocation
~\cite{wang2024orbit,zhang2025mosaic}. TxAllo balances traffic and workload,
while A-TxAllo updates allocations~\cite{txallo2023}. Our
TxAllo-inspired max-workload surrogate (TA-SUR) is defined in
Section~\ref{sec:txallo}; it is not a TxAllo reproduction.

Schism uses a co-access graph for database partitioning~\cite{curino2010}.
ALPS instead constrains whole-sender placement for the evaluated direct calls;
this does not establish safety for arbitrary contract accesses. Weighted
METIS~\cite{karypis1998metis} supplies an active-sender graph-cut baseline.

\section{System Model and Proposed Method}
\label{sec:methodology}

\subsection{System Model and Admissibility}
\label{sec:model}

The model has two separate locality requirements. Guarded-key locality
protects balances, while sender locality keeps account-nonce dependencies within
one region.

\subsubsection{Independent-barrier Execution}

Let $T$ be a transaction set and
$P:T\rightarrow\{1,\ldots,n\}$ its static region assignment. At the start of
round $k$, every region reads the same committed state $\sigma_k$. Each region
executes concurrently with the others, processes its transactions sequentially
on a private copy, and accepts a debit only if its local balance is sufficient;
an insufficient-balance debit is rejected in that execution. Regions neither
observe nor serialize with one another during the round. At the barrier, all
accepted debit and credit deltas are merged additively to form $\sigma_{k+1}$.
This idealised independent-barrier model is motivated by regional parallel
mining~\cite{chishti2021}; proof-of-work is independent of the state argument.

An ERC-20 balance is associated with both an account and a token contract. Let
$b=(a,c)$ denote the balance of account $a$ in token contract $c$. A transfer
$t=(a,d,c,x,q)$ conditionally consumes $x$ from debit key
$g(t)=(a,c)$, credits $(d,c)$, and carries account-wide nonce $q$. Credits are
unconditional additions, whereas debits are guarded non-commutative
operations.

For balance safety, all transactions that debit the same guarded key must stay
in the same region. This requirement, called \emph{guarded-key locality}, can
be written as
\[
g(t_i)=g(t_j)\quad\Longrightarrow\quad P(t_i)=P(t_j).
\]
A partition is \emph{balance-safe barrier-admissible} if, for every non-negative
starting balance vector and every same-round transfer workload, independently
validated deltas cannot merge into a negative balance. This property concerns
balance non-negativity only, not nonce validity, completeness, or liveness.

\begin{theorem}[Balance-Safety Admissibility]
\label{thm:barrier_admissibility}
Under the concurrent same-snapshot, additive-merge execution just defined,
without cross-region serialization or revalidation, a static transfer
partition is balance-safe barrier-admissible for every non-negative starting
balance vector and same-round workload if and only if it satisfies guarded-key
locality.
\end{theorem}

\begin{proof}
For sufficiency, consider a guarded key $b$ in round $k$. Guarded-key locality
implies that only one region $r$ can debit $b$. Sequential local validation in
that region gives
\[
D_r(b)\leq \sigma_k(b)+C_r(b),
\]
where $D_r(b)$ and $C_r(b)$ are the debit and credit totals of region $r$.
After the regional changes are merged,
\[
\sigma_{k+1}(b)
=\sigma_k(b)+\sum_j C_j(b)-D_r(b)
\geq \sum_{j\neq r}C_j(b)\geq0.
\]
Thus, the merged balance cannot become negative, and the same argument applies
inductively over subsequent rounds.

For necessity, suppose the static assignment places two debits of the same
guarded key in different regions in the same round, with
positive debit totals $d_1$ and $d_2$, and no credits are made to that key. If
the starting balance is $\max(d_1,d_2)$, both regions can accept their debits
because they validate against the same starting state. After the regional
changes are merged, the balance becomes
\[
\max(d_1,d_2)-d_1-d_2<0.
\]
Hence any such partition fails to be balance-safe barrier-admissible for some
starting balance and same-round workload.
\end{proof}

The necessity direction is specific to uncoordinated independent barriers.
Coordination, revalidation, or re-execution can prevent the simultaneous
acceptance used by the counterexample; guarded-key locality remains sufficient
in those systems, but need not be necessary.

\subsubsection{Sender Locality for Global Nonces}

Ethereum assigns a transaction nonce to the sending account, not to a token.
If one sender is split across regions, a transaction with a later nonce may
have to wait for an earlier transaction to commit in another region. ALPS
therefore assigns all transactions from sender $a$, across all tokens, to one
region. For the evaluated direct calls, the outer signer is also the
token debitor. Sender locality is therefore stronger than guarded-key locality
for these calls and keeps both token-balance updates and account-nonce order in
one region. Calls from one signer that debit different tokens illustrate the
distinction: their guarded keys may be separated safely by
Theorem~\ref{thm:barrier_admissibility},
while consecutive account nonces still require ordered progress. Router-mediated
calls and arbitrary contract read/write sets fall outside this implication.

\begin{corollary}[Direct-Call Locality]
\label{cor:sender_locality}
For the evaluated direct ERC-20 calls, where the outer signer is the debited
token holder, sender locality implies guarded-key locality and makes every
observed account-nonce dependency region-local.
\end{corollary}
\begin{proof}
All guarded keys $(a,c)$ belonging to sender $a$ map to the sender's single
region, and every observed transaction carrying $a$'s account nonce maps to
that same region.
\end{proof}

A nonce-aware mempool can defer a future-nonce transaction and retry it after
lower nonces commit, restoring eventual progress at the cost of extra barriers.
Section~\ref{sec:results} measures this cost and separately stress-tests
guarded-key balance safety.

\subsection{Proposed Method: ALPS}
\label{sec:alps}

ALPS uses the sender as its allocation unit. It combines semantic locality,
interaction locality, and historical-load control. This section first describes
the static allocation method and then the fixed-horizon chronological extension.

\subsubsection{Allocation Unit and Objective}

ALPS treats each active sender $a$ and its complete transaction sequence as one
indivisible unit. Let $w_a$ denote its historical transaction count, $x_a$ its
mean payload feature vector, and $e_{ab}$ the symmetrized number of observed
recorded calls in either direction between active senders $a$ and $b$. Define $W=\sum_a w_a$,
$M=\sum_{\{a,b\}}e_{ab}$, the mean regional load $\bar L=W/n$, and
$L_r=\sum_{a:z_a=r}w_a$. The exact dimensionless objective is

\begin{equation}
\label{eq:objective}
\begin{aligned}
J={}&\frac{1}{W}\sum_a w_a
 \frac{\lVert x_a-\mu_{z_a}\rVert_2^2}{s}\\
 &+\frac{\lambda_g}{M}\sum_{\{a,b\}}e_{ab}\mathbf{1}[z_a\ne z_b]\\
 &+\frac{\lambda_l}{n}\sum_{r=1}^{n}\left(\frac{L_r}{\bar L}\right)^2
\end{aligned}
\end{equation}

The heuristic reduces this objective while keeping each sender in one region
and enforcing $L_r\leq C_{\mathrm{eff}}$. A feasible cap cannot be smaller than
the largest sender, so the target is
$C_0=\max(\alpha\bar L,\max_a w_a)$. If greedy seeding exceeds $C_0$,
ALPS restarts with largest-processing-time-first (LPT) packing. It sets
$C_{\mathrm{eff}}$ to the larger of $C_0$ and the resulting maximum load.
This fallback guarantees a feasible effective cap, but does not decide
whether some other packing could meet $C_0$. In every reported run,
$\max_a w_a\leq\alpha\bar L$ and no cap relaxation was needed. Thus,
$C_0=C_{\mathrm{eff}}=\alpha\bar L$ in these runs.

ALPS computes the scale $s$ once, after the initial weighted $k$-means fit. It is
the median squared distance greater than $10^{-12}$ from each active-sender
profile to each initial prototype. ALPS uses the same value during placement, prototype updates,
and refinement. The experiments use $\alpha=1.15$, $\lambda_g=0.15$, and
$\lambda_l=0.20$. Section~\ref{sec:results} summarises graph-weight sensitivity;
therefore, $\lambda_g=0.15$ is not presented as a universal optimum. The
implementation requires $W>0$ and at least $n$ active senders. It replaces
zero values of $M$ or $s$ with one, keeps the previous prototype for an empty
region, and resolves equal-cost choices by selecting the lowest region index.

The best operating point depends on the deployment. Let $X$ be the
active-account interaction cut defined in Section~\ref{sec:method}. A
deployment may combine retrieval cost and interaction cost in the score
$D_\kappa=R_{90}+\kappa X$. Here, $\kappa$ expresses the interaction-cut
penalty in $R_{90}$-equivalent units. Under this score, ALPS is preferable to a
baseline $B$ when

\begin{equation}
\label{eq:deployment}
\kappa > \kappa^\star=
\frac{R_{90}^{\textsc{alps}}-R_{90}^{B}}{X_B-X_{\textsc{alps}}}
\end{equation}

provided $X_{\textsc{alps}}<X_B$. A non-positive threshold means that ALPS
weakly dominates for nonnegative $\kappa$. This formulation makes the retrieval--interaction trade-off
explicit instead of hiding it inside a single composite score.

The objective has three parts. The payload-distance term supports
asset-query locality. The graph term penalises interactions between active
accounts in different regions. The load term penalises uneven historical load.
A separate hard constraint limits the maximum historical load and is distinct
from the per-round block capacity $B$. Sender indivisibility is a hard rule
outside the objective, so the optimiser cannot split a sender to reduce the
objective.

Algorithm~\ref{alg:alps} gives the static heuristic. The fallback provides a
feasible cap for the refinement stage. No reported run required cap relaxation. Proposition~1
shows that refinement preserves feasibility and reduces the objective; it
does not show that ALPS finds a global optimum.

\begin{algorithm}[t]
\caption{Static ALPS: all assignments and moves keep senders whole.}
\label{alg:alps}
\small
\begin{algorithmic}[1]
\REQUIRE $T_h,n,\alpha,\lambda_g,\lambda_l$; objective $J$ in~\eqref{eq:objective}
\STATE Compute sender profiles $(w_a,x_a)$ and interaction weights $e_{ab}$
\STATE Initialise prototypes by transaction-weighted $k$-means;
 $L\leftarrow0$, $z\leftarrow\emptyset$
\STATE Set $s$ from the initial prototypes and hold it fixed
\STATE $C_0\leftarrow\max(\alpha W/n,\max_a w_a)$
\FOR{senders $a$ ordered by decreasing $w_a$, then account ID}
\STATE $F\leftarrow\{r:L_r+w_a\leq C_0\}$; if empty,
 $F\leftarrow\{\arg\min_r L_r\}$
\STATE Assign $a$ to the region in $F$ with least incremental $J$
 against placed senders; update $L$
\ENDFOR
\IF{$\max_r L_r>C_0$}
\STATE Restart packing in the same sender order, assigning each sender to
 the least-loaded region
\ENDIF
\STATE $C_{\rm eff}\leftarrow\max(C_0,\max_r L_r)$
\FOR{at most six sweeps}
\STATE Recompute transaction-weighted prototypes; retain empty ones
\FOR{senders $a$ in the same order}
\STATE Find the feasible destination minimising exact $\Delta J$;
 move $a$ and update $L$ only if $\Delta J<-10^{-12}$
\ENDFOR
\STATE Stop if no sender moved
\ENDFOR
\RETURN $z$ (ties retain the current region, otherwise lowest region ID)
\end{algorithmic}
\end{algorithm}

\paragraph{Static Time Complexity}
Let $N=|T_h|$, $A$ be the active senders, $E$ their interaction edges, $I$ the
weighted $k$-means iterations, and $S\leq6$ the refinement sweeps. Profiling
costs $O(Nd)$, weighted $k$-means $O(InAd)$, sender sorting
$O(A\log A)$ per pass, and the seed or one sweep $O(n(Ad+E))$. Thus
worst-case static time is
\begin{equation}
\label{eq:static_complexity}
O\!\left(Nd + InAd + (S+1)[A\log A+n(Ad+E)]\right).
\end{equation}
LPT adds $O(A\log A+An)$ if invoked: the implementation scans the $n$
loads to choose each sender's destination. Fallback use was not recorded
separately in the reported runs.
The current NumPy implementation materialises an $A\times n\times d$
sender--prototype difference array when it sets $s$. Its peak auxiliary
storage, excluding the input, supplied feature matrix, and returned region
list, is therefore
$O(And+Ad+E+n)$.

\begin{proposition}[Monotone Constrained Refinement]
With fixed prototypes, every accepted ALPS move strictly decreases
\eqref{eq:objective} while preserving sender locality and the effective
capacity constraint. Replacing each prototype by its transaction-weighted mean
cannot increase the semantic term.
\end{proposition}

\begin{proof}
Each accepted whole-sender move has negative exact $\Delta J$ and a feasible
destination, preserving locality and capacity. The positive normalisation $s$
is fixed throughout refinement. For fixed assignments, weighted means minimise
the semantic numerator; division by the same $s$ therefore preserves the
non-increase, so prototype updates cannot increase $J$.
The six-sweep limit may stop refinement before a one-move local optimum.
\end{proof}

\subsubsection{Fixed-Horizon Chronological Placement}

Senders seen in the history keep their assigned regions. When an unseen
sender $a$ first appears in the future stream, ALPS selects a region and pins
that sender there for the rest of the replay. The selected region is
\begin{equation}
\label{eq:chronological_score}
\begin{aligned}
z_a&=\arg\min_{r\in F_t}\{\|x_t-\mu_r\|_2^2/s_t+\lambda_g h_{tr}
 +\lambda_l\ell_r^2\},\\
h_{tr}&=\mathbf{1}[z_{\mathrm{recv}(t)}\neq\bot\ \land
 r\neq z_{\mathrm{recv}(t)}],\\
\ell_r&=L_r/\max(C_f,1).
\end{aligned}
\end{equation}
Here $x_t$ uses frozen prefix scaling, $\mu_r$ is the frozen
transaction-weighted history prototype, and $z_{\mathrm{recv}(t)}$ is the
receiver's region if already assigned, otherwise $\bot$. Both numerator and
scale use squared
Euclidean distance: $s_t=\operatorname{median}\{\|x_t-\mu_j\|_2^2:
\|x_t-\mu_j\|_2^2>10^{-12}\}$, or one if the set is empty. The semantic
ratio is therefore dimensionless, matching the implementation.
With $C_f=\alpha H_f/n$, $F_t=\{r:L_r+1\leq C_f\}$, falling back to all
regions if empty. Loads start at zero for the suffix, increase after every
routed transaction, and ties choose the lowest region ID. The semantic weight
is one in the reported runs.

The retrospective fixed-horizon replay uses the observed suffix length,
$H_f=|T_f|$, as its reference configuration. The separate prospective holdout
sets its horizon from history alone (Section~\ref{sec:metrics},
``Prospective Allocation and Queries'').
Given this horizon, each replay
placement decision uses only the payload and
placements observed so far. The capacity check is made only when a sender is
first placed. Later activity from that sender can raise the regional load above
$C_f$, so this rule does not provide a lifetime hard-cap guarantee.

\paragraph{Chronological Time Complexity}
With precomputed features, hash-map routing takes $O(1)$ expected time for a
pinned sender and $O(nd)$ for each first placement. For $F$ future
transactions and $U$ unseen senders, placement time is
\begin{equation}
\label{eq:online_complexity}
O(F+Und),
\end{equation}
and the assignment map grows by $O(U)$ entries. Encoding every suffix call
as a $d$-dimensional feature adds $O(Fd)$ time in the prospective pipeline.

A-TxAllo already updates prior allocations as workloads change~\cite{txallo2023};
the four-horizon replay tests robustness.
All replay baselines preserve history assignments and pin unseen senders
using their own rules. ALPS's replay replaces the static graph term with the
currently placed receiver indicator in~\eqref{eq:chronological_score}.

\section{Experimental Setup}
\label{sec:setup}
\label{sec:method}

\subsection{Traces and Feature Construction}

Table~\ref{tab:data} lists three Ethereum mainnet traces covering eight
ERC-20 contracts and one held-out BNB Smart Chain (BSC) trace covering a
separate set of eight tokens. D1--D3 contain only direct
\texttt{transfer(address,uint256)} calls. For these calls, the outer signer is
both the debited token owner and the account-nonce owner. Preprocessing converts observed
signer nonces to ranks within each sender; this keeps their order unchanged.
Because other account transactions are not included, these traces represent
the collected direct-transfer stream, not the full Ethereum mempool. The traces
cover non-overlapping periods on 14, 13, and 7 August 2026. D3 is approximately
one week before the other two Ethereum traces. The D2, D3, and C1 manifests
record complete scans of their requested inclusive spans. The original D1
acquisition did not retain a complete scanned-block ledger, so its scan
coverage cannot be established from the artifact.

The selector, calldata, and nonce fields have the same meaning on both
chains. C1 is a difficult case for semantic placement: one token accounts for
$94.9\%$ of recorded calls, compared with $69.7$--$72.7\%$ on Ethereum. A
separate \texttt{Transfer}-log trace adds more balance events, but it does not
identify the outer signer for router-mediated calls. The nonce analysis therefore
excludes this trace. The artifact manifests list the block
ranges, chain IDs, contract addresses, filters, hashes, RPC endpoints, and
data provenance.

\begin{table}[t]
\caption{Measured traces. Blocks/span counts heights with at least one retained
row over the requested inclusive span, not scan completeness. D2, D3, and C1
scanned every requested block; D1 has no complete scanned-block ledger.
Top token is the share of the most frequent contract; Multi-tok. is the share
of calls/events from repeat senders active in multiple tokens.}
\label{tab:data}
\centering
\small
\resizebox{\columnwidth}{!}{%
\begin{tabular}{llrrrrr}
\toprule
Trace & Chain & Calls/events & Blocks/span & Senders & Top token & Multi-tok.\\
\midrule
Direct calls (D1) & ETH & 34,326 & 513/714 & 18,747 & 69.7\% & 19.5\%\\
Prior-day (D2) & ETH & 39,425 & 713/714 & 20,719 & 70.0\% & 20.9\%\\
Prior-week (D3) & ETH & 45,893 & 499/500 & 27,963 & 72.7\% & 19.9\%\\
Cross-chain (C1) & BSC & 25,728 & 2489/2500 & 14,082 & 94.9\% & 10.3\%\\
Transfer logs & ETH & 17,445 & 81/137 & 7,195 & --- & ---\\
\bottomrule
\end{tabular}}
\end{table}

The collectors obtain the traces from public JSON-RPC endpoints. For D2, D3, and C1,
the complete-scan collectors request every height in the stated span, store
transaction hashes, and abort if any block response is missing. Their manifests
separately record the number scanned. The Blocks/span numerator in
Table~\ref{tab:data} counts only heights containing at least one retained row;
therefore 713/714, 499/500, and 2489/2500 do not indicate missing block
responses. D1 lacks that complete ledger and is reported only by its 513
represented heights. The log filter excludes eleven self-transfers,
leaving 17,445 events (Table~\ref{tab:data}). The direct-call filter
keeps calls to the listed token contracts that use the standard selector, have
nonzero decodable calldata, and name a recipient other than the sender. It
excludes router and proxy calls and removes duplicate sender nonces during
loading.

The main experiments do not filter calls by receipt status. They therefore
include on-chain calls that may have reverted. An observed call does not imply
a successful token state change. A reverted transaction still consumes its
account nonce and contributes to the locality metrics.

Raw ERC-20 values cannot be compared directly across tokens because token
decimals and price scales differ. For transaction $t$ with raw value $v_t$ and
token $c$, let
$\rho_t=\operatorname{clip}(v_t/\operatorname{median}_{j:c_j=c}v_j,0.1,20)$.
The exact clustering feature is
$x_t=[4e_c;\log(1+\rho_t)]$, where $e_c$ is the token one-hot vector; a sender
profile is the arithmetic mean of its transactions' $x_t$ vectors. The balance
stress model uses transfer amount $8\rho_t$. The feature construction adds neither Gaussian noise nor a
synthetic clustering coordinate. Thus, when transaction $k$-means splits a
dominant token, the split is based on an observed difference in transaction
amounts.

Static allocation fits token medians on the full trace. Temporal experiments
fit and freeze scaling on history; a streaming deployment would have to update
these statistics and set its planning horizon independently.

\subsection{Schemes and Execution}

The main static evaluation compares ADDR-MOD, TX-KMEANS, the sender-based
$k$-means variants, and ALPS. It does not include METIS or TA-SUR; these methods
are compared separately in Section~\ref{sec:txallo}. ADDR-MOD assigns a sender
using $a\bmod n$. TX-KMEANS clusters individual transactions, while the
sender-based methods cluster the mean features of each active sender.
S-KM-BAL also applies the $1.15\times$ historical-load target. ALPS uses the
joint objective described in Section~\ref{sec:alps}.

The evaluation tests $n\in\{2,3,4,6,8,11\}$ regions and sets each region's capacity
to 250 transactions. In the global-nonce experiment, each
(account, token) debit key starts with its total observed outgoing amount plus
a cushion of one normalised balance unit. This allows sequential execution and
any correct retry schedule to commit the full trace. The extra rounds therefore
measure ordering and partitioning effects, not failures caused by insufficient
starting balances. Each regional mempool selects ready sender/nonce entries,
commits up to its capacity, keeps future-nonce transactions, and retries them
after the barrier.

The full static sweep uses deterministic seed 0 and $k$-means
\texttt{n\_init=10}. The temporal, frontier, ablation, METIS, and TA-SUR comparisons
use three initialisations. These sensitivity runs and the exact static audit
support the allocation-sensitive conclusions. The D1 prefix-scaling
audit uses three seeds; the capacity audit and separate cross-method
allocator-runtime comparison each use five fresh initialisations.

The balance-safety experiment gives each observed (account, token)
key the same starting balance and tests seven values:
$\{1000,600,400,250,150,100,60\}$. It omits account nonces only to test
simultaneous debits of one guarded key. A
negative balance after the synthetic merge is an exact witness of a balance
violation in that run. It is not a reconstruction of historical execution.
Balances from different token contracts are never combined.

The state and scheduling experiments set proof-of-work difficulty to zero.
The evaluation reports barrier rounds and the schedule-level commit rate
$Q_s=N_c/R$, where $N_c$ is the number of committed transactions and $R$ is
the number of rounds. This measure is not wall-clock transactions per second
(TPS). Given regional capacity $B$, the ratio $Q_s/(nB)$ measures schedule
utilisation. It helps isolate dependency stalls from hashing, storage,
networking, and consensus. The simulator also has a SHA-256 path for separate
benchmarking; this evaluation makes no wall-clock claim based on it.

\subsection{Metrics and Temporal Protocol}
\label{sec:metrics}

The evaluation reports split senders and guarded keys, the share of transactions issued
by split senders, barrier rounds, deferred nonce checks, maximum-to-mean
regional load, and the active-account interaction cut. For an allocation, let
$T_{\mathrm{act}}$ contain the recorded calls whose receiver also appears as
an active sender. The interaction cut is
\[
X=\frac{|\{t\in T_{\mathrm{act}}:z_{\mathrm{sender}(t)}\neq
z_{\mathrm{receiver}(t)}\}|}{|T_{\mathrm{act}}|},
\]
Interaction coverage is $|T_{\mathrm{act}}|/|T|$. Receiver-only addresses
are not included in the cut and are not automatically counted as
cross-region. Regional load is $\max_r L_r/\bar L$. To measure
retrieval locality, the evaluation ranks regions for each token by the number of calls or
events for that token. $R_{90}$ is the number of top-ranked regions needed to
cover at least 90\% of the token's calls or events, averaged across the
evaluated tokens. A lower $R_{90}$ means that fewer regions need to be scanned;
it does not mean that measured query latency is lower. A separate
in-memory benchmark stores each region as a category array and tests
three types of query. \emph{Oracle-90}
ranks regions using the evaluated records and scans the minimum prefix covering
at least 90\%; it is an approximate, in-sample diagnostic and intentionally
omits the remaining records. \emph{History-90} learns each token's ranking and
prefix length on the first 70\% of the chronological trace, freezes that plan,
and reports achieved recall on the final 30\%. \emph{Complete} scans all regions
and returns every match. Allocations remain the static full-trace allocations
used in the head-to-head comparison, so History-90 tests the query planner, not
out-of-sample allocator fitting. After warm-up, 250 repetitions per token record
contacted regions, examined rows, result recall, median latency, and latency
interquartile range. This benchmark measures allocation-related scan work. It does not model an
index, network delay, or a distributed storage engine. History-90 excludes
tokens absent from the history: none on D1--D3, but C1's BUSD category appears
only in the suffix, with one call. Each method and seed therefore covers
eight/eight/eight/seven token categories. No category appears only in the
history. The prospective experiment includes this unseen C1 token and scans
all regions for its query.

\paragraph{Prospective Allocation and Queries}
A separate 70/30 chronological holdout tests prospective allocation and queries.
The protocol fits token medians, vocabulary, sender profiles, the interaction
graph, allocation, prototypes, and query plans using history only. It assigns
address IDs on first appearance and sets the future horizon to
$H_f=\lceil0.5|T_h|\rceil$ before evaluation. This history-based choice is
approximately $1.17|T_f|$ for a 70/30 split and differs from the fixed-horizon
replay's $H_f=|T_f|$; the suffix size does not set the prospective horizon.
ALPS assigns new senders
using~\eqref{eq:chronological_score}, while S-KM-BAL does not use the receiver
term. The causal METIS and TA-SUR extensions use
$0.15h_{tr}+0.20\ell_r^2$, with the same candidate set and sender-pinning
rule. These adaptations differ from the original streaming protocols.

Unseen tokens use a fixed out-of-vocabulary feature coordinate and the frozen
history-wide median raw amount as a fallback scale. This is a heuristic; the
fallback does not give amounts from different tokens a common economic
meaning. Queries for unseen tokens scan all regions, so all suffix tokens are
included. Six regions, three seeds, and seven preset coverage targets produce
48 allocations and 2,688 token-level query measurements. For the matched-recall
comparison, the analysis first averages tokens within each trace, method, and seed. It
then linearly interpolates rows scanned and regions contacted at suffix recalls
of $\{.80,.85,.90,.95\}$ between adjacent preset plans and averages the 12
configurations. This interpolation is descriptive: suffix results do not
select a coverage target or a deployed plan. Per-trace seed results are
provided in the artifact.

Static interaction coverage depends only on the trace and is therefore
strategy-invariant: $53.8\%$ for D1, $56.6\%$ for D2, $60.6\%$ for D3, and
$45.7\%$ for C1. This conditional metric matches ALPS's active-sender graph
while keeping the denominator explicit.

The artifact reports fixed-horizon replay over 50--80\% history fractions and
four planning horizons. Across traces, 60.0\% of future calls come from
previously unseen senders.

\section{Performance Evaluation}
\label{sec:results}

The evaluation covers balance safety, retry cost, locality, temporal robustness,
component effects, and the comparisons with graph partitioning and TA-SUR.
The main parameters are $\lambda_g=0.15$ and $\alpha=1.15$. Parameter selection
uses D1 as the development trace; the D2, D3, and C1 experiments use the same
values and provide temporally separate checks. However, each static test uses
the same trace for fitting and evaluation, so these tests are not out-of-sample
allocation tests. The static sweep and METIS head-to-head comparison cover all
six region counts (24 trace/region settings). The TA-SUR comparison covers
$n\in\{6,11\}$ (eight settings); Table~\ref{tab:headtohead} shows these two counts.
The stress, temporal, and mechanism analyses use $n=6$. The operating
frontier varies only $\lambda_g$, and each ablation removes one component.
The static sweep contains 120 trace/region/scheme measurements. The
balance-stress experiment contains 175 measurements: 140 sender-local and
35 TX-KMEANS.

\subsection{Admissibility under Payload Partitioning}

TX-KMEANS splits senders on every trace and, when the number of regions is
larger, it also splits guarded keys. Across the 96 sender-local measurements
(ADDR-MOD, both sender $k$-means methods, and ALPS over four traces and six
region counts), there are no split senders, no split guarded keys, and no
overdrawn accounts. Every method commits the full trace. By contrast,
TX-KMEANS splits 66--1{,}592 senders and up to 1{,}334 guarded keys. Across the
four traces and region counts, transactions from split senders make up
$10.3$--$44.4\%$ of each trace (Fig.~\ref{fig:sweep}(a)).

The difference between guarded-key locality and sender locality is clear
when $n=2$. Across all four traces, TX-KMEANS does not split guarded keys, but
it still splits 66--551 senders. With two regions, clustering places each
token's transactions on one side. As a result, every
$(\text{account},\text{token})$ balance stays in one region, so balance safety
is preserved. However, an account that uses several tokens can still be split
between regions. This creates cross-region dependencies for its account-wide
nonce. The result shows why guarded-key locality alone does not ensure sender
locality.

In the balance-stress experiment, all 35 TX-KMEANS cases overdraw 6--48
accounts, while all 140 sender-local cases overdraw none. Overdraft counts need
not rise as starting balances fall: a smaller balance can cause a regional
debit to fail before conflicting debits are merged.

\subsection{Retry Cost of Sender Fragmentation}

\begin{figure*}[t]
\centering
\includegraphics[width=.66\textwidth]{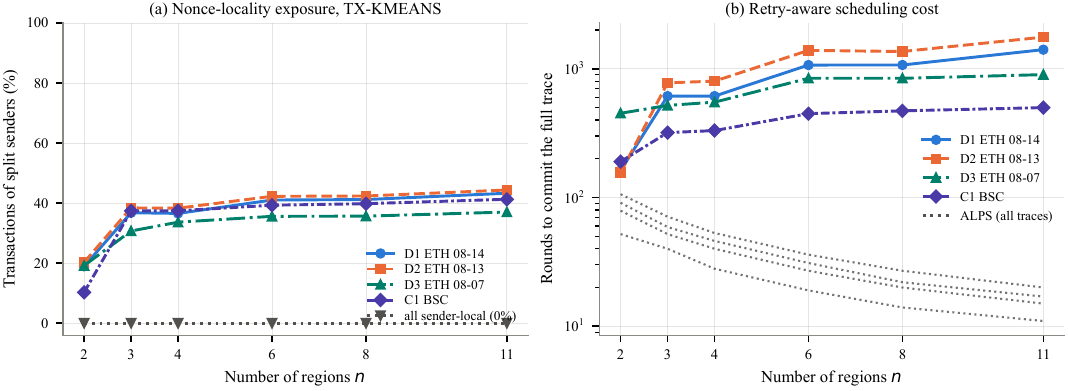}
\caption{Sender fragmentation across the four direct-call traces. (a) TX-KMEANS
exposes transactions to cross-region nonce dependencies; sender-local methods
have zero exposure. (b) Barrier rounds after nonce-aware retries.}
\label{fig:sweep}
\end{figure*}

After nonce retries, every method commits the full trace. TX-KMEANS needs
156--1{,}760 rounds versus 11--106 for ALPS and performs up to $3.13$ million
future-nonce checks. At $n=6$, it needs about $24$--$45\times$ as many rounds
(Fig.~\ref{fig:sweep}(b)). This measures the cost
of sender fragmentation, not an ALPS speedup over admissible baselines: ALPS
and balanced sender $k$-means both need 27 rounds on D1.

\subsection{Locality and Load Trade-offs}

Compared with ADDR-MOD, ALPS improves both locality measures in all 24
trace/region settings: $R_{90}$ falls by $18.8$--$68.5\%$ and interaction cut
by $35.2$--$75.9\%$. Static load stays within the $1.15$ target, at the cost
of allocator computation (Section~\ref{sec:components}).

Balanced sender $k$-means also satisfies the locality requirements. Relative
to it, ALPS reduces interaction cut in all 24 settings by $12.8$--$82.5\%$.
$R_{90}$ improves in 19 settings, ties in two, and worsens in three: D1 and
D2 at $n=6$ and D3 at $n=4$.

For D1 at $n=6$, the score in~\eqref{eq:deployment} favours ALPS over balanced
sender $k$-means only when $\kappa>\kappa^\star=1.94$. At larger region counts,
ALPS often weakly dominates on both measures.

\begin{figure*}[t]
\centering
\includegraphics[width=.66\textwidth]{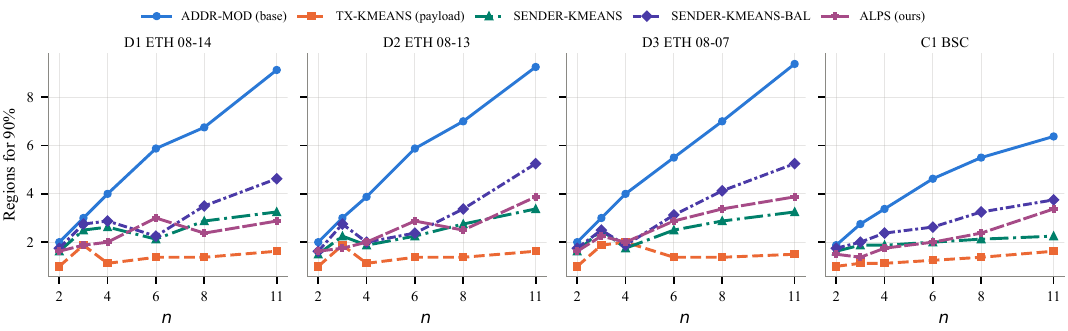}
\caption{Regions needed to cover 90\% of token calls on each direct-call trace.
TX-KMEANS violates sender locality; the other methods
keep senders whole.}
\label{fig:locality}
\end{figure*}

At $n=11$, ALPS lowers $R_{90}$ by $10.0$--$37.8\%$ relative to balanced
sender $k$-means on all four traces (Fig.~\ref{fig:locality}). Unconstrained
SENDER-KMEANS achieves strong semantic locality but reaches load $4.45$;
the capacity-aware methods stay at or below $1.15$.

\subsection{Component Analysis and Allocator Overhead}
\label{sec:components}

Removing the semantic term raises $R_{90}$ to
$5.00/5.25/4.88/4.12$ on D1/D2/D3/C1, while it lowers the interaction cut.
Removing the capacity constraint raises load to $1.28$--$1.52$, above the
measured $1.15$ maximum-imbalance target. Setting $\lambda_g=0$ removes the
interaction term. This variant is not identical to balanced sender $k$-means:
it uses transaction-weighted prototypes and exact objective refinement.

The recorded static graph-weight curves may flatten or reverse above $0.35$. This is
consistent with the non-convex search; the results do not establish one
universally best weight.

A five-seed, six-region audit of
$\alpha\in\{1.05,1.10,1.15,1.25,1.50\}$ never relaxes its cap. Raising
$\alpha$ from 1.05 to 1.15 lowers the cut on every trace; further changes are
non-monotone. The artifact reports seed variation within each trace.

Allocator computation is noticeable at this scale. For D1 prefixes of
5,000, 10,000, 20,000, and 34,326 calls, fresh single-worker runs over three
seeds take median profile-and-allocation times of 2.50, 5.32, 8.08, and
12.60~s on an Intel i9-14900. On the full trace, which has 18,747 active
senders and 16,120 interaction edges, the peak process working set is
248.4~MiB. No run raises the capacity bound. These measurements describe
allocator overhead; they are not production TPS measurements.

A separate comparison uses five seeds and fresh processes with six regions.
The trace-wise median times are $<0.01$~s for ADDR-MOD,
$0.16$--$0.26$~s for TX-KMEANS, $0.29$--$0.68$~s for S-KM-BAL,
$0.13$--$0.28$~s for METIS, $4.17$--$6.88$~s for TA-SUR, and
$10.99$--$15.74$~s for ALPS. The timings exclude CSV loading and include the
profile or graph construction required by each method.

\subsection{Comparison with Graph Partitioning and TA-SUR}
\label{sec:txallo}

Sender-weighted METIS produces no split senders in all 72 runs. Across the
24 trace/region settings, ALPS has an $R_{90}$ that is
18.2--64.4\% lower than METIS (mean 39.4\%). METIS, in turn, has an
interaction cut that is 32.9--91.1\% lower than ALPS (mean 63.4\%), and its
maximum load is 1.058. This result shows the difference between the two
objectives. METIS uses the account-interaction graph, while $R_{90}$ measures
how token activity is spread across regions.

\begin{table*}[t]
\caption{Head-to-head allocation results at the two reported region counts.
Entries are three-seed means. $R$ is $R_{90}$, $X$ is active-account
interaction cut, and $L$ is maximum-to-mean load; lower is better.}
\label{tab:headtohead}
\centering
\scriptsize
\setlength{\tabcolsep}{3.2pt}
\begin{tabular}{@{}ccccc@{\quad}ccc@{\quad}ccc@{}}
\toprule
& & \multicolumn{3}{c}{ALPS} & \multicolumn{3}{c}{METIS-SENDER} &
\multicolumn{3}{c}{TA-SUR}\\
Trace & $n$ & $R$ & $X$ & $L$ & $R$ & $X$ & $L$ & $R$ & $X$ & $L$\\
\midrule
D1 & 6  & 3.04 & .263 & 1.150 & 4.67 & .083 & 1.000 & 4.92 & .119 & 1.010\\
D1 & 11 & 2.88 & .314 & 1.135 & 8.08 & .122 & 1.030 & 7.33 & .166 & 1.156\\
D2 & 6  & 2.96 & .246 & 1.123 & 4.62 & .092 & 1.000 & 5.00 & .125 & 1.008\\
D2 & 11 & 3.75 & .320 & 1.147 & 7.75 & .134 & 1.030 & 7.50 & .186 & 1.206\\
D3 & 6  & 2.88 & .524 & 1.150 & 5.04 & .235 & 1.001 & 4.75 & .156 & 1.106\\
D3 & 11 & 3.83 & .444 & 1.150 & 7.62 & .295 & 1.058 & 7.75 & .211 & 1.665\\
C1 & 6  & 2.00 & .236 & 1.073 & 3.88 & .152 & 1.000 & 3.62 & .197 & 1.008\\
C1 & 11 & 3.25 & .349 & 1.150 & 5.62 & .215 & 1.049 & 5.71 & .253 & 1.177\\
\bottomrule
\end{tabular}
\end{table*}

TA-SUR uses Louvain initialisation and
candidate-community moves~\cite{txallo2023}. Its graph includes receiver-only
accounts with zero local-call weight, whereas the ALPS and METIS graphs use
active senders. TA-SUR targets the maximum of a
workload proxy $\sigma_r$: local transaction count plus $(\eta-1)$ times
incident cross-shard edge weight. Move screening updates the source and
destination proxy loads; it does not recompute every affected neighbour, so
accepted moves need not decrease the exact maximum proxy load. Ties keep the
current assignment. We set $\eta=2$ and stop after eight sweeps or a sweep
without a move. Results average three seeds over eight trace/region settings.
TA-SUR does not implement TxAllo's published throughput objective, protocol,
or A-TxAllo epoch updates; its results cannot establish TxAllo throughput.

TA-SUR assigns each account to one shard and records no split
senders or guarded keys in the eight trace/region settings. It therefore also
meets the locality condition in Section~\ref{sec:model}. The two methods,
however, favour different objectives. Compared with ALPS, the
surrogate lowers the active-account cut in all eight settings by
$16.7$--$70.2\%$ (mean $45.0\%$). ALPS lowers $R_{90}$ in all eight settings
by $38.1$--$60.8\%$ (mean $46.0\%$). These percentages are relative changes
computed from the unrounded three-seed mean of each metric in each trace/region
setting; they are not averages of seed-wise percentage changes. The
surrogate gives more weight
to cross-region interactions. ALPS also includes a semantic-distance term to
improve retrieval locality; $R_{90}$ measures the resulting locality. At $n=11$, the
surrogate allows loads of $1.16$--$1.67$. Static ALPS keeps its
effective load at or below $1.15$.

A simple cost model describes when the retrieval benefit may
justify the higher interaction cut. For one recorded call, let $q$ be
the number of token queries drawn uniformly across the evaluated categories,
as in $R_{90}$. Let $c_q$ be the cost of scanning one region, $c_x$ the cost
of one cross-region active interaction, and $p$ the fraction of calls eligible
for the interaction measure. The expected cost, in common units, is
\[
C=q c_q R_{90}+p c_x X.
\]
Under this model, ALPS is cheaper than METIS when
$q c_q/c_x>p(X_{\mathrm{ALPS}}-X_{\mathrm{METIS}})/
(R_{90}^{\mathrm{METIS}}-R_{90}^{\mathrm{ALPS}})$. Using the measured
$p=0.457$--$0.606$, the threshold is $0.020$--$0.081$ across
Table~\ref{tab:headtohead}. The corresponding threshold against TA-SUR is
$0.011$--$0.119$. These thresholds cover operating costs before allocator
computation. A deployment with a different query mix should replace $R_{90}$
with the weighted mean for that mix. The model therefore makes clear when
retrieval locality may justify a higher interaction cut; it does not claim
that ALPS is always better.

In the five-seed, fresh-process, full-trace allocator measurements reported in
Section~\ref{sec:components}, ALPS takes 10.87--15.45~s more than METIS to
allocate the regions. A deployment must amortise this computation and account
for interaction, migration, and index-rebuilding costs. Complete queries scan
all regions and rows, so these experiments show no scan saving for them.

Table~\ref{tab:retrieval} reports the query scan results. Oracle-90 gives
ALPS 96.2\% recall, so it is an approximate result, not a complete query.
Under History-90, ALPS reaches 91.4\% recall while scanning 2.74 regions and
4,873 rows. Compared with METIS and TA-SUR, it scans 38.8--39.7\% fewer
regions and 41.8\% fewer rows. Its recall is also 2.9--4.1 percentage points
higher. S-KM-BAL contacts 8.6\% fewer regions than ALPS, but ALPS scans
15.1\% fewer rows and has 7.8 percentage points higher recall.

A complete query scans all six regions and returns every match. The
retrospective in-memory timings do not establish distributed or equal-recall
latency gains. The artifact reports the full frozen-plan recall frontier;
the allocations in Table~\ref{tab:retrieval} fit the full trace retrospectively.

\begin{table}[t]
\caption{Six-region in-memory token-query scan work over four traces and three
allocation seeds. Columns average tokens; History-90 plans are frozen from the
first 70\% of each trace.}
\label{tab:retrieval}
\centering
\scriptsize
\setlength{\tabcolsep}{2.5pt}
\begin{tabular}{@{}lrr|rrr@{}}
\toprule
& \multicolumn{2}{c|}{Oracle-90} & \multicolumn{3}{c}{History-90}\\
Method & Reg. & Rows & Reg. & Rows & Recall\\
\midrule
S-KM-BAL & 2.68 & 17,604 & 2.51 & 5,738 & .836\\
METIS    & 4.55 & 28,067 & 4.48 & 8,369 & .885\\
TA-SUR   & 4.57 & 28,088 & 4.55 & 8,368 & .873\\
ALPS     & 2.72 & 15,991 & 2.74 & 4,873 & .914\\
\bottomrule
\end{tabular}
\end{table}

The artifact reports sensitivity to TA-SUR's $\eta$ and sweep cap. ALPS
keeps lower $R_{90}$ throughout; TA-SUR's cut advantage holds in all tested
configurations through $\eta=3$ and 10 of 12 at $\eta=4$. All tested sweep
caps give identical metrics.

\subsection{Prospective Allocation and Receipt Checks}
\label{sec:prospective_results}
Table~\ref{tab:prospective} reports the history-only method with a preset
90\% coverage target. ALPS reaches 90.78\% mean suffix recall and scans 4,404
rows. The comparators reach 79.10--88.46\% recall and scan 5,338--8,344 rows.
All 48 allocations keep each sender in one region. The complete-query and
cold-token controls return all matches. The causal interaction coverage is
34.79\%. ALPS has 6.1 times the interaction cut of METIS$+$C (.592 versus
.097) and a higher maximum-to-mean load (1.534 versus 1.191).

ALPS therefore favours retrieval at the expense of interaction locality and
load. Chronological placement has no lifetime load cap. The prospective
holdout's local query timings used different Python environments and overlapping
runs, so the comparison uses scan work rather than latency. This limitation is
specific to the prospective holdout; retrospective timings are recorded in the
artifact.

\begin{table}[t]
\caption{Prospective allocation and queries: 70/30 holdout, six regions, three
seeds, 90\% historical coverage target. Query columns average all suffix
tokens/seeds; $X$ and load average 12 trace/seed configurations per method.
$+$C denotes the causal extension used here.}
\label{tab:prospective}
\centering
\scriptsize
\setlength{\tabcolsep}{3pt}
\begin{tabular}{@{}lrrrrr@{}}
\toprule
Method & Recall & Regions & Rows & $X$ & Load\\
\midrule
S-KM-BAL & .7910 & 2.95 & 5,338 & .773 & 1.671\\
METIS$+$C & .8846 & 4.58 & 8,312 & .097 & 1.191\\
TA-SUR$+$C & .8467 & 4.63 & 8,344 & .092 & 1.179\\
ALPS & .9078 & 2.82 & 4,404 & .592 & 1.534\\
\bottomrule
\end{tabular}
\end{table}

\begin{figure}[t]
\centering
\includegraphics[width=\columnwidth]{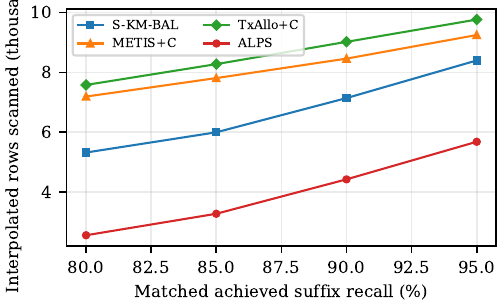}
\caption{Prospective matched-recall scan work. Each point linearly interpolates
between adjacent plans whose coverage targets were fixed from history before
the suffix; lines are descriptive and do not select a suffix-tuned plan.}
\label{fig:prospective_equal_recall}
\end{figure}

Figure~\ref{fig:prospective_equal_recall} compares scan work at a common
achieved recall. At 90\% recall, interpolation gives 4,419 rows and 2.94
regions for ALPS. The corresponding estimates are 7,139 rows and 3.97 regions
for S-KM-BAL, 8,459 rows and 4.71 regions for METIS$+$C, and 9,020 rows and
5.06 regions for TA-SUR$+$C. These are descriptive interpolations between
frozen plans, rather than executed equal-recall plans or latency measurements.
The 4,404 rows in Table~\ref{tab:prospective} directly average the preset
90\%-coverage plan, whose mean recall is 90.78\%; Figure~\ref{fig:prospective_equal_recall}
first interpolates each trace/method/seed configuration to 90\% achieved recall
and then averages 12 estimates. Because interpolation and averaging do not
commute, its 4,419-row estimate is not a monotonicity comparison with 4,404.

With an ideal per-region inverted index, each returned match would require
one posting read. At equal recall, this would not reduce the number of postings
read because of the allocation. Placement could still reduce the number of
regions contacted. Figure~\ref{fig:prospective_equal_recall} therefore provides
evidence about unindexed scan work and region fanout, not about indexed
databases or end-to-end query speed.

At matched 90\% recall, ALPS contacts 1.77 fewer regions than METIS$+$C,
but its conditional cut is .495 higher. The history-prefix static allocator
takes 9.36~s for ALPS versus 0.124~s for METIS$+$C on average; future routing
and query execution are excluded. The artifact provides illustrative rebuild
amortisation scenarios.

The prospective sensitivity test varies
$\lambda_g\in\{.15,.60,2.40\}$ in both history fitting and causal placement.
The protocol and query targets stay fixed across four traces and three seeds;
no parameter is selected using suffix results. At the 90\% target, the mean
cuts are .592, .434, and .179. The corresponding recalls are 90.78\%,
91.45\%, and 89.26\%; scanned rows are 4,404, 5,262, and 6,564; and loads
are 1.534, 1.614, and 1.551. The 0.67 percentage-point increase in mean
recall at $\lambda_g=.60$ is descriptive and is not a significance claim.

The artifact reports variation across seeds within each trace separately from
variation across the four different traces. The pooled standard deviation
across 12 configurations is only a descriptive summary. A clean-environment
rerun reproduced the non-timing experimental metrics in the reported tables;
this reproducibility check excluded timing measurements.
The packaged deterministic analysis also regenerates
Figure~\ref{fig:prospective_equal_recall}.
A higher graph weight reduces interaction cut but increases scan
work and does not reliably improve load.

The receipt audit samples 100 calls uniformly without replacement from each
trace (seed 0). All 300 Ethereum samples had matching block transactions,
successful receipts, and exact \texttt{Transfer} logs for contract, sender,
recipient, and raw amount; all 100 C1 samples also had successful receipts
and exact matching \texttt{Transfer} logs. No sampled call reverted or remained
unavailable after retries.
The artifact records the responses and classifications. This sample does not
validate every call or reconstruct historical balances; the main experiments
still use the full unfiltered call traces.

\FloatBarrier

\section{Conclusion and Future Work}
Guarded-key locality exactly characterises balance-safe partitions in the
uncoordinated same-snapshot additive-merge model; sender locality additionally
keeps nonce dependencies local for the evaluated direct calls. ALPS uses these
constraints to combine semantic, interaction, and load objectives, meeting its
static load target in every reported run.
Empirically, ALPS improves retrieval scan work but trades interaction locality
and prospective load against graph-oriented methods. It is therefore suitable
when selective-query savings outweigh cut, imbalance, and rebuild costs; the
results establish neither universal superiority nor production-speed gains.
Chronological placement provides no lifetime load guarantee.
Generality is limited by short direct-call traces, sample-only receipt
validation, absent historical-balance reconstruction, in-memory queries, and a
TxAllo-inspired surrogate comparison. Future work will study receipt-aware archive
replay, general read/write sets, indexed queries, migration, and protocol
integration.

\section*{Data and Code Availability}
The code, selected input traces, dataset manifests, recorded experimental
outputs, and reproduction instructions are available at
\url{https://github.com/niloycste/ALPS}. The repository includes the scripts
used to regenerate the reported tables and figures.

\bibliographystyle{IEEEtran}
\bibliography{references}

\end{document}